\documentclass[letterpaper]{article} 
\usepackage{aaai2027}  
\usepackage[hyphens]{url}  
\usepackage{graphicx} 
\usepackage{natbib}  
\usepackage{caption} 
\usepackage{amssymb} 
\usepackage[ruled,linesnumbered,noend]{algorithm2e}
\usepackage{amsmath}
\usepackage{booktabs}
\usepackage{multirow}
\usepackage{threeparttable}
\usepackage[table]{xcolor}
\usepackage{adjustbox}
\usepackage{amsthm}
\newtheorem{theorem}{Theorem}
\usepackage{array}

\newcommand{\Rmnum}[1]{\uppercase\expandafter{\romannumeral #1}}
\title{Saliency-Constrained Feature-domain Unfolding Network for Infrared-Visible Image Fusion}
\author{
Xue Wang\textsuperscript{\rm 1,\rm 2}, Chengchao Wang\textsuperscript{\rm 3}, Cong Bi\textsuperscript{\rm 2}, Runzhuo Ma\textsuperscript{\rm 4}, Wenhua Qian\textsuperscript{\rm 2}, Zheng Guan\textsuperscript{\rm 2}\corresponding
}
\affiliations{
    \textsuperscript{\rm 1}School of Artificial Intelligence, Nanyang Normal University\\
    \textsuperscript{\rm 2}School of Information Science and Engineering, Yunnan University\\
        \textsuperscript{\rm 3}College of Physics and Information Engineering, Zhaotong University\\
            \textsuperscript{\rm 4}Department of Electrical and Electronic Engineering, Hong Kong Polytechnic University\\
            wangxue2026@nynu.edu.cn,  gz\_627@sina.com

}

\begin{document}
\maketitle

\begin{abstract}
Deep unfolding networks provide an interpretable route for infrared and visible image fusion (IVIF), yet most existing unfolding models still rely on either independent source-image decomposition or residual learning. As a result, feature-level interaction remains limited, and cross-modal complementary saliency is not explicitly modeled. To address this challenge, we propose a Saliency-Constrained Unfolding Network (SCUN), a feature-domain low-rank unfolding framework for IVIF. SCUN reformulates fusion as an optimization problem over the fused representation itself: a low-rank component captures global structure, a sparse component preserves local details, and a saliency constraint aligns the fused feature gradient with the cross-modal residual feature. Unfolding the resulting ADMM-style updates yields three interpretable modules: a Low-Rank Decomposer, a Detail Preserver, and a Saliency Constraint Solver. We further introduce an adaptive gated MS-SSIM loss that changes the structural constraint according to local modal discrepancy. Extensive experiments on multiple public datasets demonstrate that SCUN achieves higher-quality fusion results and improves performance on downstream detection tasks compared with SOTA methods. 
\end{abstract}

\section{Introduction}
Infrared and visible image fusion aims to integrate thermal saliency from infrared images with texture and appearance cues from visible images. It is useful in surveillance, autonomous driving, and all-weather scene understanding, where either modality alone can be unreliable \cite{1,Yang2025Information,3,4,5,6,wang2026efficient,Li_2026_CVPR,liu2026streaming,11647354}. Traditional methods based on multi-scale transforms, sparse representation, and low-rank decomposition offer mathematical transparency but depend heavily on handcrafted operators and fixed fusion rules \cite{7,8,9,zhang2026dpafuse,li2024contourlet}. Recent deep models learn stronger nonlinear mappings, but many of them are empirically assembled and remain difficult to interpret \cite{1,2,3,4,28,30,li2025difiisr,liu2024infrared,11641024}.

\begin{figure}[t]
    \centering
    \includegraphics[width=0.96\linewidth]{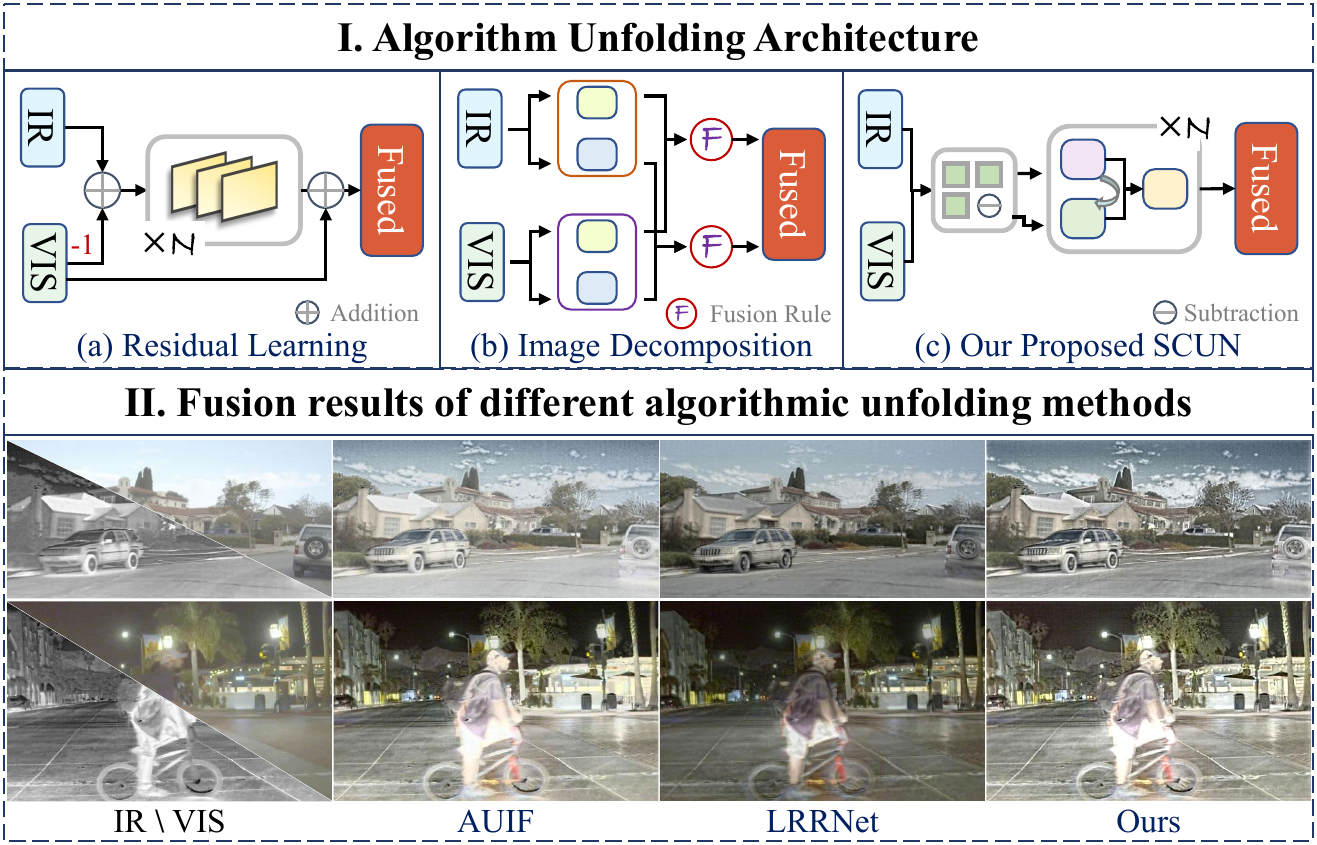}
    \caption{Research motivation. Existing unfolding methods either correct one source through residual learning or independently decompose source images before fusion. SCUN instead decomposes the initial fusion feature under an infrared-visible residual constraint, jointly modeling structure, detail, and cross-modal discrepancy to retain visible texture and infrared targets.}
    \label{fig:motivation}
\end{figure}

Deep unfolding networks (DUNs) have become attractive for IVIF because they convert iterations of an optimization algorithm into trainable network stages \cite{16,17,18,19,20,42}. However, current DUN-based IVIF methods still inherit two limitations. First, several methods formulate decomposition at the source-image level, which weakens interaction between infrared and visible features, as shown in Fig.~\ref{fig:motivation}-II. Second, saliency is often injected through auxiliary losses or residual prediction rather than modeled as a constraint in the optimization problem. As a result, the fused image may preserve either visible details or infrared targets, but not both consistently. For example, as depicted in Fig.~\ref{fig:motivation}-I, image-level residual unfolding methods in (a), such as DM-Fusion \cite{16} and DeRUN \cite{17}, do not decompose a shared fused representation. Similarly, source-wise decomposition methods in (b), such as AUIF \cite{18} and LRRNet \cite{19}, process each modality separately and weaken cross-modal interaction.

To better capture the complementary structure of the two modalities, we revisit IVIF from the perspective of optimizing the fused feature representation. The key idea is to move low-rank decomposition from independent source images to the fused feature domain. In this formulation, the fused feature is decomposed into a low-rank structural component and a sparse detail component, while a cross-modal residual feature explicitly guides saliency preservation. This gives a direct answer to the central fusion question: which part should be globally shared, which part should preserve local detail, and where should the fused representation emphasize modal discrepancy?

Based on this formulation, we propose SCUN, a saliency-constrained feature-domain unfolding network. SCUN unfolds an ADMM-style solver into a compact architecture with three semantically aligned modules: Low-Rank Decomposer (LRD), which captures global structural information through low-rank decomposition; Detail Preserver (DP), which incorporates sparsity and gradient constraints to retain local texture details; and Saliency Constraint Solver (SCS), which enforces consistency between the fused representation and source-image saliency. In addition, we design a gated multi-scale structural similarity loss that dynamically adjusts the strength of structural consistency according to modal discrepancy, further improving the preservation of salient structures. Our contributions are summarized as follows:
\begin{itemize}
    \item We formulate a feature-domain low-rank decomposition model in which the initial fusion feature provides a common reference for base and detail components and the residual feature supplies a saliency constraint.
    \item We unfold the derived updates into SCUN with LRD, DP, and SCS modules for global structure, local texture, and residual-guided feature correction.
    \item We design an adaptive gated MS-SSIM loss and validate SCUN across four public benchmarks, degraded scenarios, and downstream object detection, alongside an efficiency analysis.
\end{itemize}

\section{Related Work}

\textbf{Infrared-visible image fusion.}
Traditional IVIF methods rely on handcrafted decompositions and fusion rules, including multi-scale decomposition, sparse representation, and low-rank representation \cite{liu2026bridging,tang2026controlfusion,xu2026deno,wang2026multi,26,27,wang2026rethinking,wang2026beyond}. These methods function either as direct transformative mechanisms for source image decomposition or as intermediate feature extraction frameworks to formulate sophisticated fusion strategies \cite{Yang2026Multilevel,wang2026integral,10438886}. Despite the transparency and controllability afforded by their meticulous manual design, these traditional methods exhibit inherent limitations in their capacity to perform robustly under complex environmental conditions \cite{36,37}. Deep IVIF methods use CNNs, generative models, autoencoders, and transformers to improve visual quality or high-level performance \cite{kang2026text, 28,33,34}. These methods often obtain strong empirical results, but their fusion mechanism is typically implicit. Nevertheless, as foundational components for high-level vision tasks, researchers have proposed semantic-driven \cite{1,3,24} and degradation-aware \cite{2,10,11,16,17} methods to broaden the practical applications of image fusion and to better facilitate cascaded fusion with high-level visual tasks.

\noindent \textbf{Unfolding-based fusion.} DUNs connect optimization priors and learnable networks \cite{29,31,32}, which introduce auxiliary variables within optimization problems and subsequently employ algorithm unfolding to decompose the original problem into data fitting and regularization subproblems. For IVIF, AUIF \cite{18}, LRRNet \cite{19}, DM-Fusion \cite{16}, DeRUN \cite{17}, and attribution-guided unfolding \cite{42} show that model priors can reduce redundancy and improve interpretability. Nevertheless, these methods mainly unfold image-level decomposition or residual restoration objectives. Zhao et al. \cite{18} were the first to propose a deep unfolding fusion network based on two-scale decomposition. Subsequently, Li et al. \cite{19} proposed a learnable representation model for fusion tasks, where the fusion network architecture was guided by optimization algorithms that generated learnable models. Xu et al. \cite{16} customized multiple domain knowledge network modules through loss functions to model compact and interpretable deep-driven multi-modal image fusion. Despite the impressive achievements of these methods, their designs frequently operate at the single-image level, overlooking the rich representational capabilities within the feature domain. Furthermore, the neglect of explicit modeling of inter-modal mutual information hinders their ability to balance the preservation of salient features with background textures during the solution process. SCUN instead formulates low-rank decomposition on the fused feature representation and embeds cross-modal saliency as a solver constraint.

\section{Proposed Method}\label{sec:method}
\subsection{Motivation and Problem Formulation}

Conventional low-rank fusion first decomposes each source image and then applies a fusion rule to the resulting components. To expose the limitation of this source-wise view, consider an image-domain model that directly assigns infrared structure to a base component and visible gradients to a detail component:
\begin{equation}
\min_{B,D}\frac{1}{2}\|B-I_{ir}\|_F^2+\alpha\|\nabla D-\nabla I_{vi}\|_F^2+\beta\|B\|_*+\gamma\|D\|_1.
\label{eq:image_model}
\end{equation}

Although interpretable, Eq.~\eqref{eq:image_model} uses inconsistent references for $B$ and $D$ and cannot model their interaction. It also remains at the image level and therefore neither exploits feature-space representations nor explicitly constrains complementary saliency. The low-rank component $B$ captures global structure and low-frequency information, including dominant thermal targets and overall brightness from the infrared image. The sparse component $D$ focuses on local details and high-frequency visible textures, such as edges and fine scene structures. Extending this interpretation to the feature domain provides richer representations while retaining explicit structural and detail priors.

\begin{figure*}[t]
    \centering
    \includegraphics[width=0.96\textwidth]{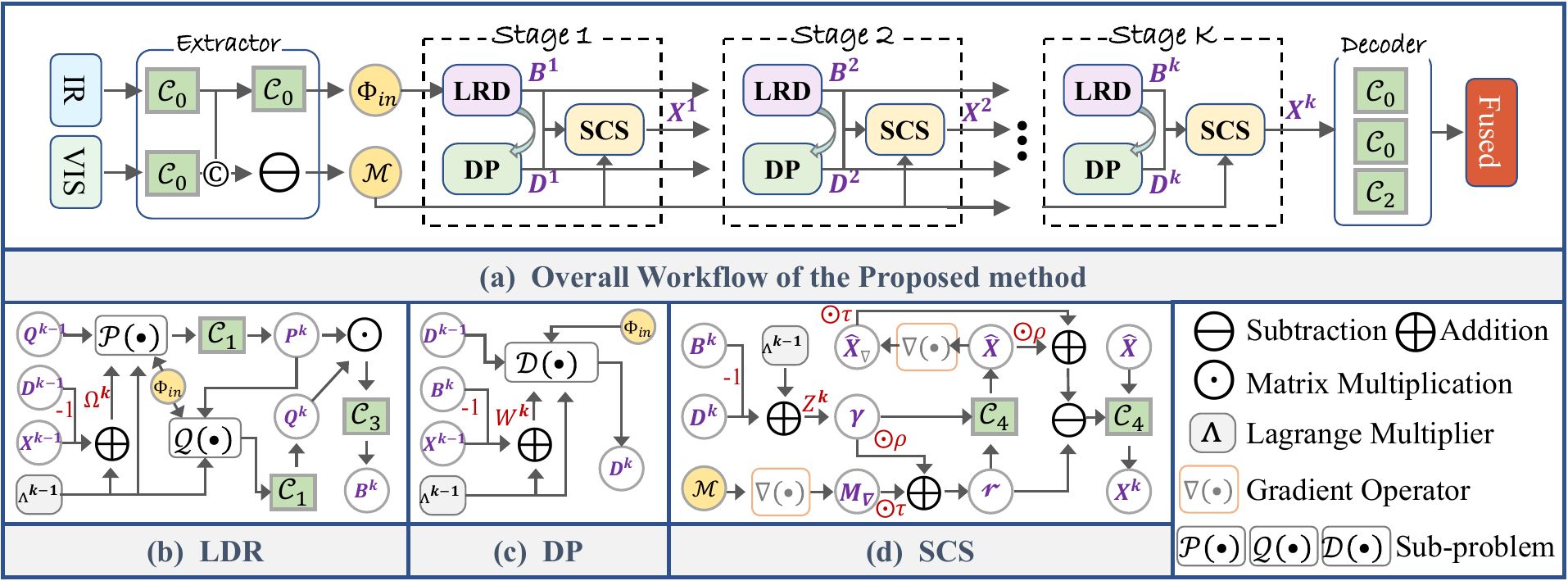}
    \caption{Overall SCUN architecture and the unfolded LRD, DP, and SCS modules. Every module corresponds to one subproblem in Eq.~\eqref{eq:admm_updates}.}
    \label{fig:architecture}
\end{figure*}

SCUN moves decomposition to a common feature domain. An extractor maps $I_{ir}$ and $I_{vi}$ to $\Phi_{ir},\Phi_{vi}\in\mathbb{R}^{C\times H\times W}$ and produces an initial fused feature $\Phi_{in}$. Their signed discrepancy
\begin{equation}
\mathcal{M} = \Phi_{ir} - \Phi_{vi}
\label{eq:residual_feature}
\end{equation}
serves as a cross-modal discrepancy prior. Large responses highlight regions where one modality contributes information absent in the other, while the low-rank anchor on $B$ and the Laplacian term in Eq.~\eqref{eq:x_system} suppress isolated noise. We decompose the fused feature into a low-rank base $B$ and sparse detail $D$:
\begin{equation}
\begin{aligned}
\min_{B,D} \frac{1}{2}\|B-\Phi_{in}\|_F^2
&+\alpha\|\nabla D-\nabla\Phi_{in}\|_F^2+\beta\|B\|_* \\
&+\gamma\|D\|_1+\kappa\|\nabla(B+D-\mathcal{M})\|_F^2 .
\end{aligned}
\label{eq:base}
\end{equation}

The first term anchors global structure to the common fused feature. The gradient term transfers local texture into $D$, while the nuclear and $\ell_1$ norms impose low-rank and sparse priors. Most importantly, the last term couples $B$ and $D$ and aligns their reconstructed gradient with $\mathcal{M}$. Modal discrepancy is therefore part of the solver rather than a post-hoc attention map or auxiliary loss.

\begin{theorem}[Well-posedness]
For finite-dimensional feature tensors and $\alpha,\beta,\gamma,\kappa>0$, Eq.~\eqref{eq:base} is proper, lower semicontinuous, convex, and coercive in $(B,D)$, and thus admits a minimizer. If its quadratic restriction is positive definite on the active variables, the minimizer is unique.
\end{theorem}
\noindent\textbf{Proof sketch.} The squared terms, nuclear norm, and $\ell_1$ norm are proper lower semicontinuous convex functions. The first squared term controls $B$ and the $\ell_1$ term controls $D$, establishing coercivity in finite dimensions. Positive definiteness gives strict convexity. The complete proof is provided in the Appendix.

\subsection{Variable Splitting and ADMM Optimization}
Directly optimizing the nuclear norm is expensive. We use $B=PQ$ and the factorization identity
\begin{equation}
\|B\|_*=\min_{P,Q}\frac{1}{2}(\|P\|_F^2+\|Q\|_F^2).
\end{equation}
Introducing an auxiliary fused feature $X$ separates the saliency term from the base-detail decomposition:
\begin{equation}
\begin{aligned}
\min_{P,Q,D,X}\;&G(P,Q)+H(D)+\kappa\|\nabla(X-\mathcal{M})\|_F^2,\\
\text{s.t.}\;&X=PQ+D,
\end{aligned}
\label{eq:constrained}
\end{equation}
where
\begin{equation}
\begin{aligned}
G(P,Q)&=\tfrac{1}{2}\|PQ-\Phi_{in}\|_F^2+\tfrac{\beta}{2}(\|P\|_F^2+\|Q\|_F^2),\\
H(D)&=\alpha\|\nabla D-\nabla\Phi_{in}\|_F^2+\gamma\|D\|_1.
\end{aligned}
\end{equation}

The scaled augmented Lagrangian is
\begin{equation}
\begin{aligned}
\mathcal{L}=&G(P,Q)+H(D)+\kappa\|\nabla(X-\mathcal{M})\|_F^2\\
&+\frac{\rho}{2}\left\|X-PQ-D+\frac{\Lambda}{\rho}\right\|_F^2,
\end{aligned}
\label{eq:lagrangian}
\end{equation}
with multiplier $\Lambda$ and penalty $\rho>0$. ADMM alternates four interpretable updates:
\begin{equation}
\begin{aligned}
(P,Q)^{(k)}&=\arg\min_{P,Q}\mathcal{L}(P,Q,D^{(k-1)},X^{(k-1)},\Lambda^{(k-1)}),\\
D^{(k)}&=\arg\min_D\mathcal{L}(P^{(k)},Q^{(k)},D,X^{(k-1)},\Lambda^{(k-1)}),\\
X^{(k)}&=\arg\min_X\mathcal{L}(P^{(k)},Q^{(k)},D^{(k)},X,\Lambda^{(k-1)}),\\
\Lambda^{(k)}&=\Lambda^{(k-1)}+\rho(X^{(k)}-P^{(k)}Q^{(k)}-D^{(k)}).
\end{aligned}
\label{eq:admm_updates}
\end{equation}

Let $\Omega^{(k)}=X^{(k-1)}-D^{(k-1)}+\Lambda^{(k-1)}/\rho$. Alternating minimization of the first subproblem gives ridge-regression updates:
\begin{equation}
\begin{aligned}
P^{(k)}=&[\Phi_{in}+\rho\Omega^{(k)}](Q^{(k-1)})^T\\
&\cdot[(1+\rho)Q^{(k-1)}(Q^{(k-1)})^T+\beta I]^{-1},\\
Q^{(k)}=&[(1+\rho)(P^{(k)})^TP^{(k)}+\beta I]^{-1}\\
&\cdot(P^{(k)})^T[\Phi_{in}+\rho\Omega^{(k)}].
\end{aligned}
\label{eq:pq_updates}
\end{equation}

For $D$, define $W^{(k)}=X^{(k-1)}-P^{(k)}Q^{(k)}+\Lambda^{(k-1)}/\rho$. The differentiable part has gradient
\begin{equation}
\nabla_D\mathcal{J}=2\alpha\nabla^T(\nabla D-\nabla\Phi_{in})+\rho(D-W^{(k)}),
\end{equation}
and proximal gradient descent yields
\begin{equation}
D^{(k)} = \mathcal{S}_{\zeta\gamma}(D^{(k-1)} - \zeta \nabla_D \mathcal{J}).
\label{eq:d_update}
\end{equation}

The $X$ subproblem has the linear optimality condition
\begin{equation}
(\kappa\nabla^T\nabla+\tfrac{\rho}{2}I)X^{(k)}=\kappa\nabla^T\nabla\mathcal{M}+\tfrac{\rho}{2}Z^{(k)},
\label{eq:x_system}
\end{equation}
where $Z^{(k)}=P^{(k)}Q^{(k)}+D^{(k)}-\Lambda^{(k-1)}/\rho$. Equations~\eqref{eq:pq_updates}--\eqref{eq:x_system} determine the architecture rather than merely serving as training regularizers.

\subsection{Network Unrolling}
Figure~\ref{fig:architecture} unfolds $K$ ADMM iterations into a trainable network. Each stage receives the common feature $\Phi_{in}$, saliency prior $\mathcal{M}$, and previous states $(P,Q,D,X,\Lambda)$, and returns updated states through LRD, DP, and SCS.

\noindent \textbf{Feature extraction and initialization.}
Two shallow convolutional branches extract $\Phi_{ir}$ and $\Phi_{vi}$. Their interaction generates $\Phi_{in}$, while subtraction produces $\mathcal{M}$. The solver is initialized as
\begin{equation}
\begin{aligned}
P^{(0)}&=\Phi_{in}+\epsilon_P, & Q^{(0)}&=\mathbf{1}+\epsilon_Q,\\
D^{(0)}&=\nabla\Phi_{in}, & X^{(0)}&=\Phi_{in},\qquad \Lambda^{(0)}=0,
\end{aligned}
\end{equation}
where $\mathbf{1}$ denotes an all-ones tensor, and $\epsilon_P, \epsilon_Q$ are small perturbations. Here, $\Phi_{in}$ aggregates source information and is progressively refined across stages, while the signed residual feature $\mathcal{M}$ supplies cross-modal discrepancy cues.

\noindent \textbf{Low-Rank Decomposer.}
LRD implements the role of the $(P,Q)$ subproblem. Exact inverse operations would be costly for spatial features, so LRD uses a $3\times3$--$1\times1$--$3\times3$ convolutional block: the first layer captures spatial context, the $1\times1$ layer performs cross-channel fusion, and the final $3\times3$ layer refines the representation. The learned update is
\begin{equation}
\begin{aligned}
U_P^{(k)}&=\mathcal{P}(Q^{(k-1)},\Phi_{in},\Omega^{(k)}),&P^{(k)}&=\mathcal{C}_1(U_P^{(k)}),\\
U_Q^{(k)}&=\mathcal{Q}(P^{(k)},\Phi_{in},\Omega^{(k)}),&Q^{(k)}&=\mathcal{C}_2(U_Q^{(k)}),
\end{aligned}
\end{equation}
where $\mathcal{P}$ and $\mathcal{Q}$ retain the numerator-variable dependencies of the ridge updates. The updated $P^{(k)}$ is then used to estimate $Q^{(k)}$, following the alternating order of the original solver. A depthwise-separable block reconstructs
\begin{equation}
B^{(k)}=\mathcal{C}_3(P^{(k)}\odot Q^{(k)}).
\end{equation}

Rather than computing spatial matrix inverses, LRD preserves the alternating dependencies of Eq.~\eqref{eq:pq_updates} via convolutions and mixes channel-wise Hadamard products through $\mathcal{C}_3$ as a compact low-rank surrogate.

\noindent \textbf{Detail Preserver.}
DP follows Eq.~\eqref{eq:d_update}. Fixed Sobel kernels compute $\nabla D^{(k-1)}$ and $\nabla\Phi_{in}$; flipped kernels implement the adjoint $\nabla^T$. A learnable step size $\zeta^{(k)}$ controls gradient descent, and a parameterized soft threshold realizes the proximal map of the $\ell_1$ prior.
Specifically, the module first forms the Sobel-gradient difference, applies flipped Sobel kernels to approximate $\nabla^T(\nabla D-\nabla\Phi_{in})$, and combines it with the quadratic-penalty response. The learnable step and threshold preserve the operator sequence of the proximal update while adapting the sparsity level to the input features.
In the analytical recurrence, the quadratic response contains $P^{(k)}Q^{(k)}$; the implemented recurrence substitutes the learned proxy $B^{(k)}=\mathcal{C}_3(P^{(k)}\odot Q^{(k)})$. The same proxy is used in SCS and the multiplier update below.

\noindent \textbf{Saliency Constraint Solver.}
SCS uses a two-stage design for the linear system in Eq.~\eqref{eq:x_system}. The initial-solution stage computes the Laplacian of $\mathcal{M}$, combines it with $Z^{(k)}$, and uses a three-layer convolutional network with a residual connection to generate $\widehat X^{(k)}$. It first forms
\begin{equation}
\begin{aligned}
Z^{(k)}&=B^{(k)}+D^{(k)}-\Lambda^{(k-1)}/\rho^{(k)},\\
R^{(k)}&=\kappa\nabla^T\nabla\mathcal{M}+\tfrac{\rho^{(k)}}{2}Z^{(k)},
\end{aligned}
\end{equation}
and sets $\widehat{X}^{(k)}=Z^{(k)}+\mathcal{C}_4(R^{(k)})$. The residual-correction stage substitutes this estimate into the left-hand side, computes the equation residual,
\begin{equation}
\begin{aligned}
e^{(k)}&=R^{(k)}-(\kappa\nabla^T\nabla+\tfrac{\rho^{(k)}}{2}I)\widehat{X}^{(k)},\\
X^{(k)}&=\widehat{X}^{(k)}+\mathcal{C}_5(e^{(k)}),
\end{aligned}
\end{equation}
and predicts a correction through a two-layer convolutional mapping. The learnable $\rho^{(k)}$ adapts constraint strength, after which $\Lambda^{(k)}=\Lambda^{(k-1)}+\rho^{(k)}(X^{(k)}-B^{(k)}-D^{(k)})$. Across the $K$ stages, $\zeta^{(k)}$, $\rho^{(k)}$, the DP soft threshold, and $\mathcal{C}_1$ to $\mathcal{C}_5$ are learned independently per stage, whereas Sobel kernels are fixed and $\kappa$ is absorbed into the learned SCS residual scaling.

\begin{figure}[t]
\centering
\includegraphics[width=\linewidth]{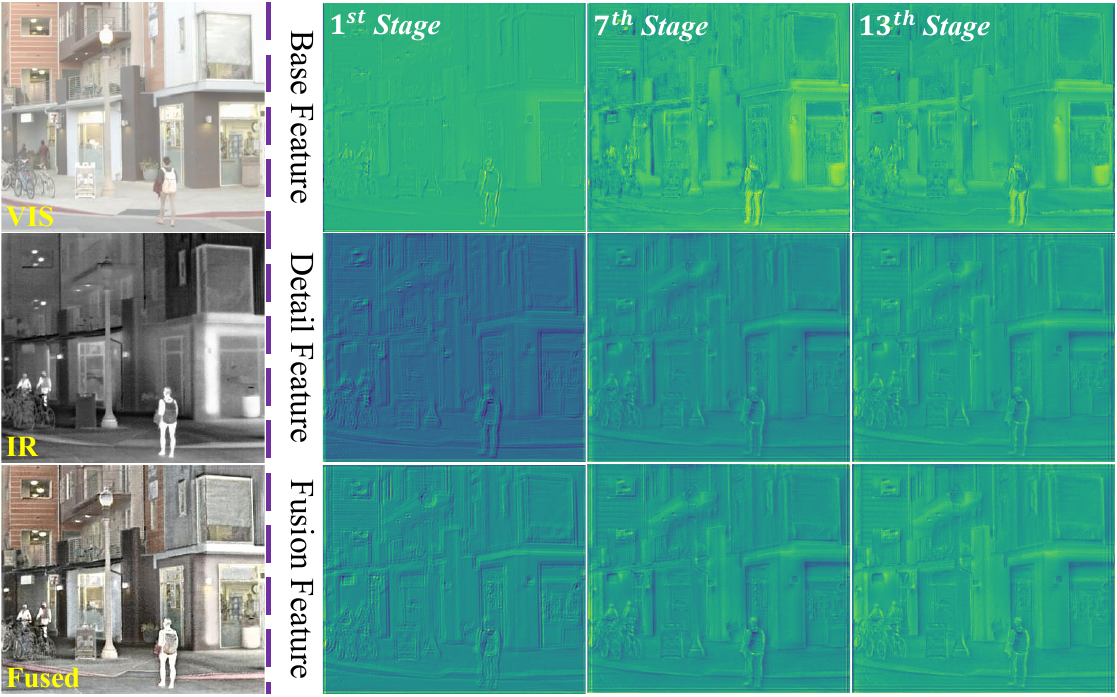}
\caption{Evolution of base, detail, and fused features. LRD stabilizes global structure, DP sharpens local texture, and SCS progressively injects salient cross-modal evidence.}
\label{fig:feature_evolution}
\end{figure}

\begin{figure}[!t]
    \centering
    \includegraphics[width=0.48\textwidth]{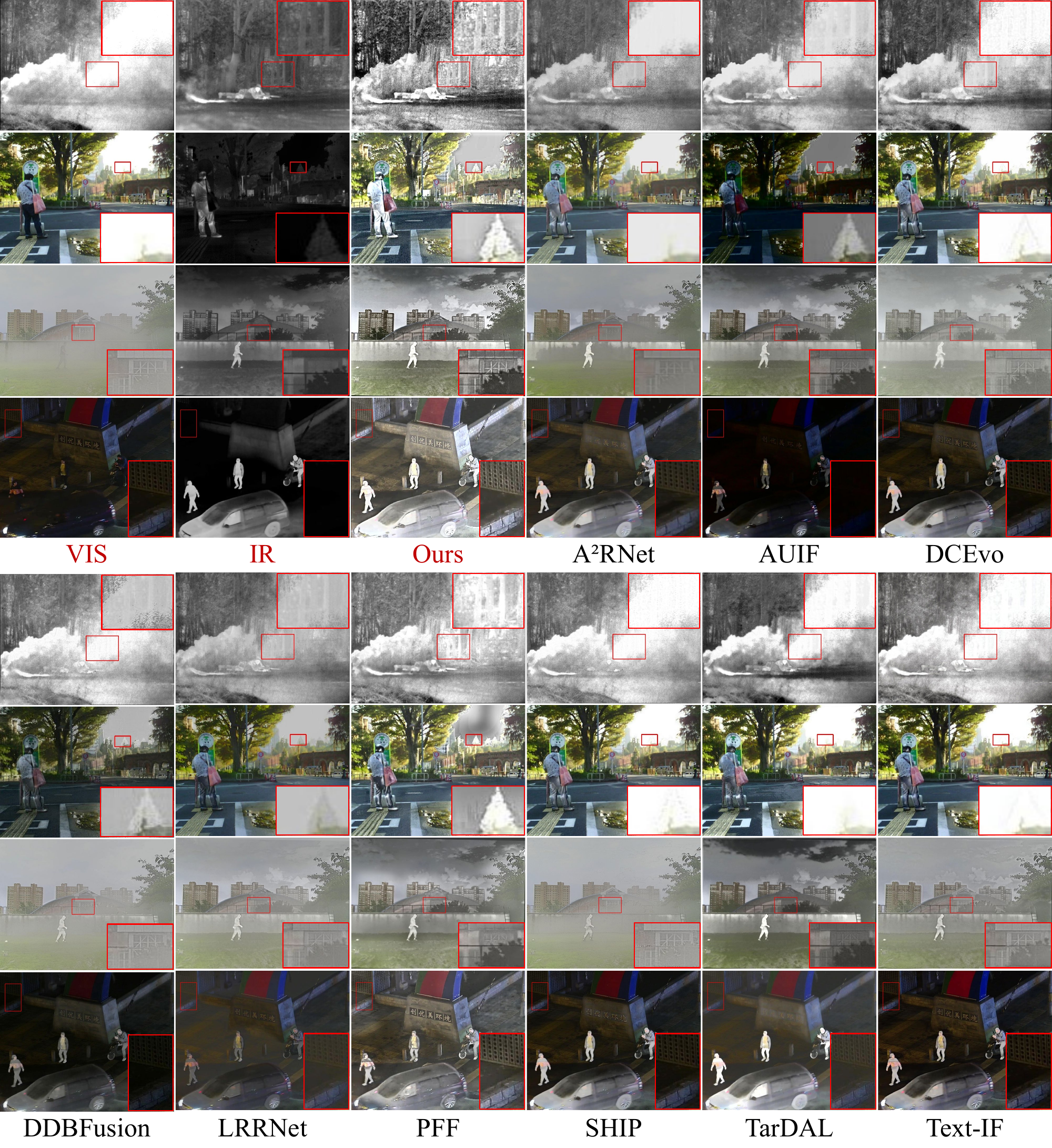}
    \caption{Qualitative comparison on representative test scenes. SCUN better preserves infrared targets and visible textures.}
    \label{fig:qualitative}
\end{figure}
After $K$ stages, the decoder maps $X^{(K)}$ to $I_f$. Figure~\ref{fig:feature_evolution} shows the intended division of labor: base features become structurally stable, detail features emphasize edges, and fused features progressively recover both scene texture and thermal targets.

\subsection{Gated Training Objective}
The optimization model constrains latent variables, while end-to-end image supervision ensures photometric and perceptual quality. We use
\begin{equation}
\mathcal{L}_{total}=\mathcal{L}_{fid}+\lambda_1\mathcal{L}_{str}+\lambda_2\mathcal{L}_{edge},
\end{equation}
with $\mathcal{L}_{fid}=\|I_f-I_{ir}\|_1+\|I_f-I_{vi}\|_1$. A fixed structural target is unsuitable because visible texture should dominate in low-discrepancy areas, whereas high-discrepancy areas often contain infrared targets. Let $\mathcal{R}_I=I_{ir}-I_{vi}$ and $\mathcal{W}=\mathrm{Norm}(\|\mathcal{R}_I\|^2)\in[0,1]$. The gated structural loss is
\begin{equation}
\begin{aligned}
\mathcal{L}_{str}=&[1-\mathrm{MS\text{-}SSIM}(I_f,\mathrm{Norm}(\mathcal{R}_I))]\odot\mathcal{W}\\
&+[1-\mathrm{MS\text{-}SSIM}(I_f,I_{vi})]\odot(1-\mathcal{W}).
\end{aligned}
\end{equation}

The gate therefore changes supervision spatially rather than selecting one source globally. Finally,
\begin{equation}
\mathcal{L}_{edge}=\|\nabla I_f-\max(\nabla I_{ir},\nabla I_{vi})\|_1
\end{equation}
preserves the strongest source gradient and complements the multi-scale structural term.

\begin{table}[!t]

\centering
\small
\renewcommand\arraystretch{1.1} 
\setlength\tabcolsep{9pt} 
\resizebox{\linewidth}{!}{
\begin{tabular}{c|c|cccccc}
\toprule
\multicolumn{2}{c|}{\textbf{Method}} & \textbf{EN} & \textbf{SF} & \textbf{SD} & \textbf{CC} & \textbf{SCD} & \textbf{VIFF} \\ 
\midrule
\multirow{10}{*}{\rotatebox[origin=c]{90}{\textbf{TNO}}} 
& A$^2$RNet    & 7.053          & 3.429          & 9.475          & 0.462          & 1.651          & 0.555          \\
& AUIF      & 6.960          & 4.534          & 9.132          & 0.507          &  \textbf{1.865} & \underline{0.784}          \\
& DCEvo     & 6.915          & 4.015          & 9.294          & 0.460          & 1.662          & 0.438          \\
& DDBFusion & 6.979          & 4.218          & 9.172          & \underline{0.508}          & \underline{1.784}          & 0.599          \\
& LRRNet    & 7.046          & 3.806          & 9.172          & 0.436          & 1.531          & 0.461          \\
& PFF       & 7.174          & \underline{5.683}          & 9.275          & 0.423          & 1.496          & 0.634          \\
& SHIP      & 6.927          & 4.761          & 9.255          & 0.442          & 1.578          & 0.403          \\
& TarDAL    & 7.129          & 4.715          & 9.462          & 0.469          & 1.670          & 0.631          \\
& Text-IF   & \underline{7.209}          & 5.182          & \underline{9.536}          & 0.454          & 1.692          & 0.700          \\
& Ours      &  \textbf{7.537} &  \textbf{8.895} &  \textbf{10.120} &  \textbf{0.513} & 1.759          &  \textbf{1.426} \\ 
\midrule
\multirow{10}{*}{\rotatebox[origin=c]{90}{\textbf{MSRS}}}  
& A$^2$RNet    & 6.604          & 3.493          & 8.562          & 0.603          & 1.483          & 0.663          \\
& AUIF      & 4.462          & 3.200          & 5.240          & 0.599          & 1.074          & 0.435          \\
& DCEvo     & 6.645          & 4.520          & 8.356          & 0.605          & \underline{1.663}          & 0.835          \\
& DDBFusion & 6.114          & 3.463          & 7.380          & \textbf{0.643}          & 1.333          & 0.423          \\
& LRRNet    & 6.194          & 3.309          & 7.822          & 0.515          & 0.793          & 0.430          \\
& PFF       & \underline{7.003}          & \underline{6.411}          & \underline{8.723}          & 0.560          & 1.210          & \underline{1.071}          \\
& SHIP      & 6.440          & 4.635          & 8.152          & 0.595          & 1.510          & 0.786          \\
& TarDAL    & 6.492          & 4.840          & 8.217          & 0.587          & 1.420          & 0.824          \\
& Text-IF   & 6.738          & 4.674          & 8.520          & 0.598          &  \textbf{1.696} & 0.913          \\
& Ours      &  \textbf{7.526} &  \textbf{10.300} &  \textbf{9.838} &  \underline{0.621} & 1.466          &  \textbf{1.442} \\ 
\midrule
\multirow{10}{*}{\rotatebox[origin=c]{90}{\textbf{M$^3$FD}}}  
& A$^2$RNet    & 6.728          & 3.470          & 9.104          & 0.519          & 1.496          & 0.430          \\
& AUIF      & 7.140          & 5.541          & 9.402          & 0.567          &  \textbf{1.871} & \underline{0.839}          \\
& DCEvo     & 6.836          & 5.526          & 9.944          & 0.500          & 1.482          & 0.516          \\
& DDBFusion & 6.787          & 3.869          & 9.193          & \textbf{0.578}          & 1.653          & 0.425          \\
& LRRNet    & 6.407          & 4.223          & 9.320          & 0.541          & 1.461          & 0.400          \\
& PFF       & 6.918          & \underline{6.189}          & 9.162          & 0.472          & 1.266          & 0.691          \\
& SHIP      & 6.826          & 6.026          & \underline{10.010}         & 0.466          & 1.309          & 0.473          \\
& TarDAL    & \underline{7.149}          & 4.861          & 9.712          & 0.509          & 1.546          & 0.549          \\
& Text-IF   & 6.928          & 6.180          & 9.880          & 0.500          & 1.507          & 0.619          \\
& Ours      &  \textbf{7.592} &  \textbf{10.450} &  \textbf{10.530} &  \underline{0.568} & \underline{1.776}          &  \textbf{1.647} \\ 
\midrule
\multirow{10}{*}{\rotatebox[origin=c]{90}{\textbf{LLVIP}}} 
& A$^2$RNet    & 7.079          & 3.288          & \underline{9.297}          & 0.671          & 1.489          & 0.597          \\
& AUIF      & 5.147          & 4.180          & 6.296          &  {0.689} & 0.983          & 0.374          \\
& DCEvo     & \underline{7.112}          & 5.604          & 9.131          & 0.678          & 1.583          & 0.771          \\
& DDBFusion & 6.439          & 3.828          & 8.077          & \textbf{0.738}          & 1.271          & 0.388          \\
& LRRNet    & 5.795          & 3.501          & 6.889          & 0.656          & 0.666          & 0.248          \\
& PFF       & 7.073          & \underline{7.795}          & 9.036          & 0.585          & 0.940          & \underline{0.945}          \\
& SHIP      & 7.018          & 5.728          & 9.024          & 0.674          & 1.501          & 0.728          \\
& TarDAL    & 6.969          & 4.778          & 8.986          & 0.657          & 1.454          & 0.685          \\
& Text-IF   & 7.016          & 6.091          & 8.769          &\underline{0.700}          & \underline{1.603}          & 0.861          \\
& Ours      &  \textbf{7.642} &  \textbf{10.060} &  \textbf{10.180} & 0.687          &  \textbf{1.615} &  \textbf{1.851} \\ 
\bottomrule
\end{tabular}}
\caption{Quantitative comparison results on test datasets. \textbf{Boldface} and underline show the best and second-best values, respectively. }
\label{tab1}
\end{table}

\section{Experiments}
\subsection{Setup}
Our SCUN model is implemented on hardware consisting of an NVIDIA 2080Ti GPU with 11GB memory. We train SCUN with Adam for 10 epochs using batch size 8 and an initial learning rate of $10^{-4}$, halved every two epochs. Stage-wise learnable parameters are randomly initialized, whereas the hyperparameters $\lambda_1$, $\lambda_2$, and $K$ are set to 4, 1.3, and 13 via validation analysis. SCUN is trained on 180 RoadScene pairs, cropped into 13,000 $128\times128$ patches, and validated on 40 pairs. Testing uses TNO (40 pairs), MSRS (361), M$^3$FD (300), and LLVIP (300). We compare with PFF \cite{7}, AUIF \cite{18}, LRRNet \cite{19}, Text-IF \cite{2}, TarDAL \cite{3}, SHIP \cite{33}, DDBFusion \cite{34}, A$^2$RNet \cite{35}, and DCEvo \cite{4} using EN, SF, SD, CC, SCD, and VIFF; higher is better. 

\subsection{Main Fusion Results}

\textbf{Qualitative comparison.} Figure~\ref{fig:qualitative} compares results under smoke, haze, and low illumination. SCUN retains thermal targets such as flames and pedestrians while preserving visible structures in trees, buildings, roads, and dark facades. LRRNet loses part of the complementary information, consistent with its independent image-level decomposition of the source modalities. Although PFF preserves substantial scene information, artifacts remain in the sky. The highlighted regions show less target washout than A$^2$RNet and DCEvo and fewer overexposed or texture-poor areas than AUIF and TarDAL.

\noindent \textbf{Quantitative comparison.} Table~\ref{tab1} reports all six metrics. SCUN ranks first in EN, SF, SD, and VIFF on every dataset, while CC and SCD remain competitive. The consistent gains in information content, spatial detail, and perceptual fidelity across four test sets support the visual observations.

\begin{figure}[!t]
\centering
\includegraphics[width=\linewidth]{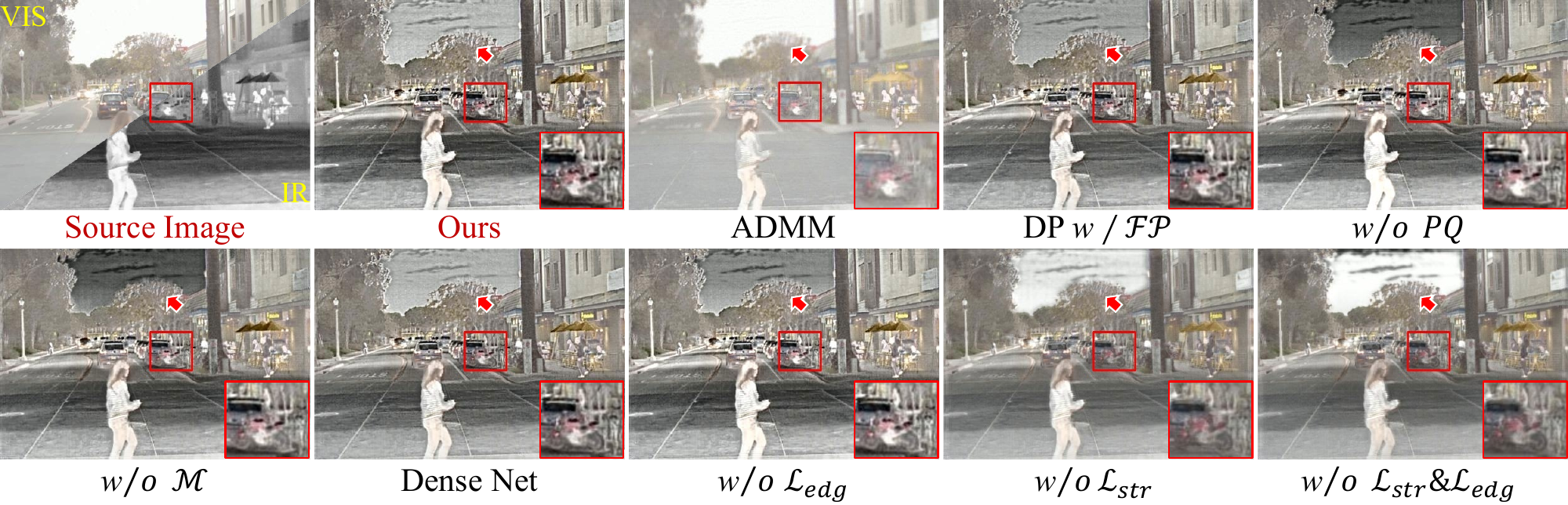}
\caption{Qualitative ablation. The complete SCUN retains salient targets and visible texture more faithfully than its variants.}
\label{fig:ablation_visual_main}
\end{figure}

\begin{figure}[!t]
\centering
\includegraphics[width=0.48\textwidth]{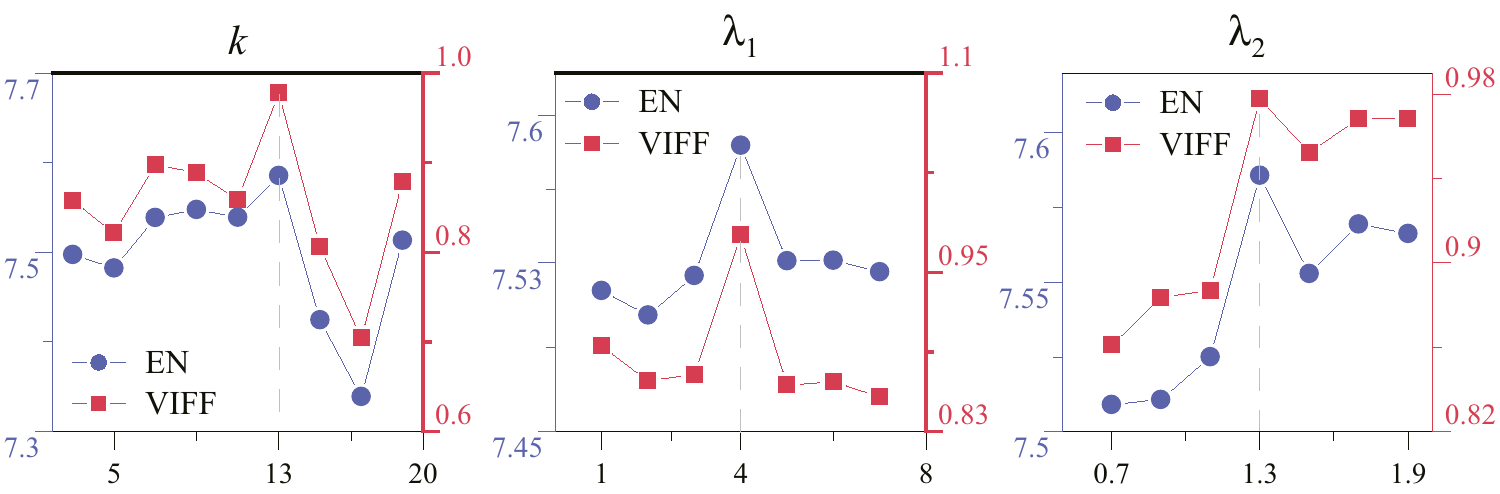}
\caption{Sensitivity of $K$, $\lambda_1$, and $\lambda_2$.}
\label{fig:paremeters}
\end{figure}

\begin{table}[!t]

\centering
\small
\renewcommand\arraystretch{1.1} 
\setlength\tabcolsep{9pt} 
\resizebox{\linewidth}{!}{
\begin{tabular}{c|cccccc}
\toprule
\textbf{Case} & {\textbf{EN}} & {\textbf{SF}} & {\textbf{SD}} & {\textbf{CC}} & {\textbf{SCD}} & {\textbf{VIFF}} \\ 
\midrule
ADMM      & 7.07          & 3.86          & 9.39          & 0.46          & 1.57          & 0.68          \\
DP $w/\mathcal{FP}$ & 7.47          & 8.78          & 10.1          & 0.62          & 1.68          & 0.86          \\
$w/o$ $PQ$     & 7.51          & 7.83          & 10.3          & 0.57          & 1.59          & 0.66          \\
$w/o$ $\mathcal{M}$       & 7.39          & 4.97          & 10.2          & 0.63          & 1.75          & 0.55          \\
Dense Net     & 7.04          & 4.11          & 9.81          & 0.54          & 1.26          & 0.29          \\
$w/o$ $\mathcal{L}_{str}$     & 7.39          & 5.03          & 10.2          & 0.62          & 1.68          & 0.54          \\
$w/o$ $\mathcal{L}_{edge}$     & 7.54          & 8.82          & 10.2          & 0.61          & 1.70          & 0.86          \\
$w/o$ $\mathcal{L}_{str}\&\mathcal{L}_{edge}$  & 7.48          & 8.56          & 10.4          &  \textbf{0.63} & 1.73          & 0.76          \\

Ours      &  \textbf{7.59} &  \textbf{9.15} &  \textbf{10.6} & 0.63 &  \textbf{1.76} &  \textbf{0.98} \\ 
\bottomrule
\end{tabular}}
\caption{Ablation study of different components in our proposed SCUN. The best values are highlighted in \textbf{bold}.}
\label{tab:ablation}
\end{table}

\begin{figure}[!t]
\begin{minipage}[t]{0.47\textwidth}
\centering
\includegraphics[width=\linewidth]{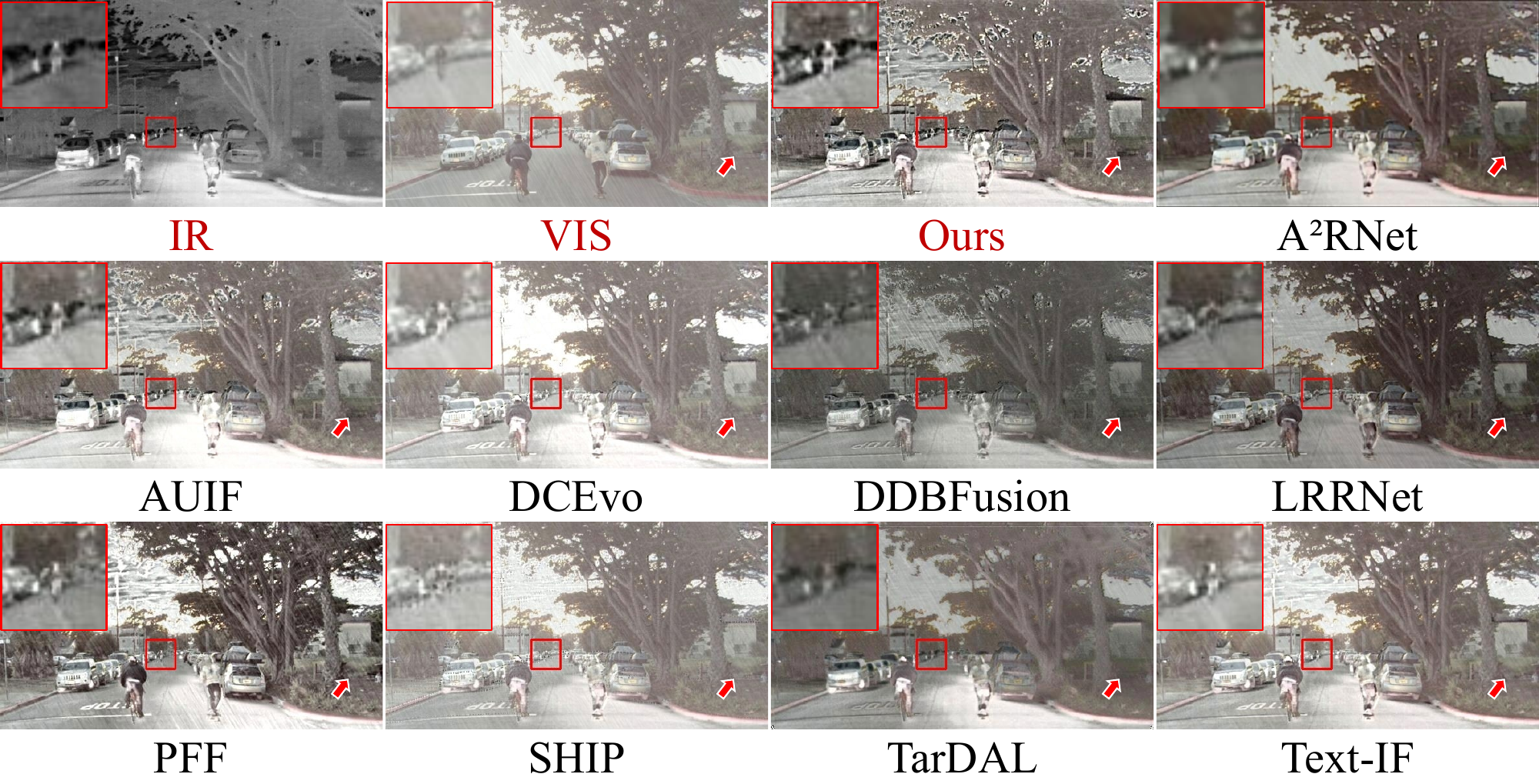}
\captionof{figure}{Qualitative comparison under rain degradation.}
\label{fig:rain_main}
\end{minipage}
\hfill

\begin{minipage}[!t]{0.47\textwidth}
\centering
\includegraphics[width=\linewidth]{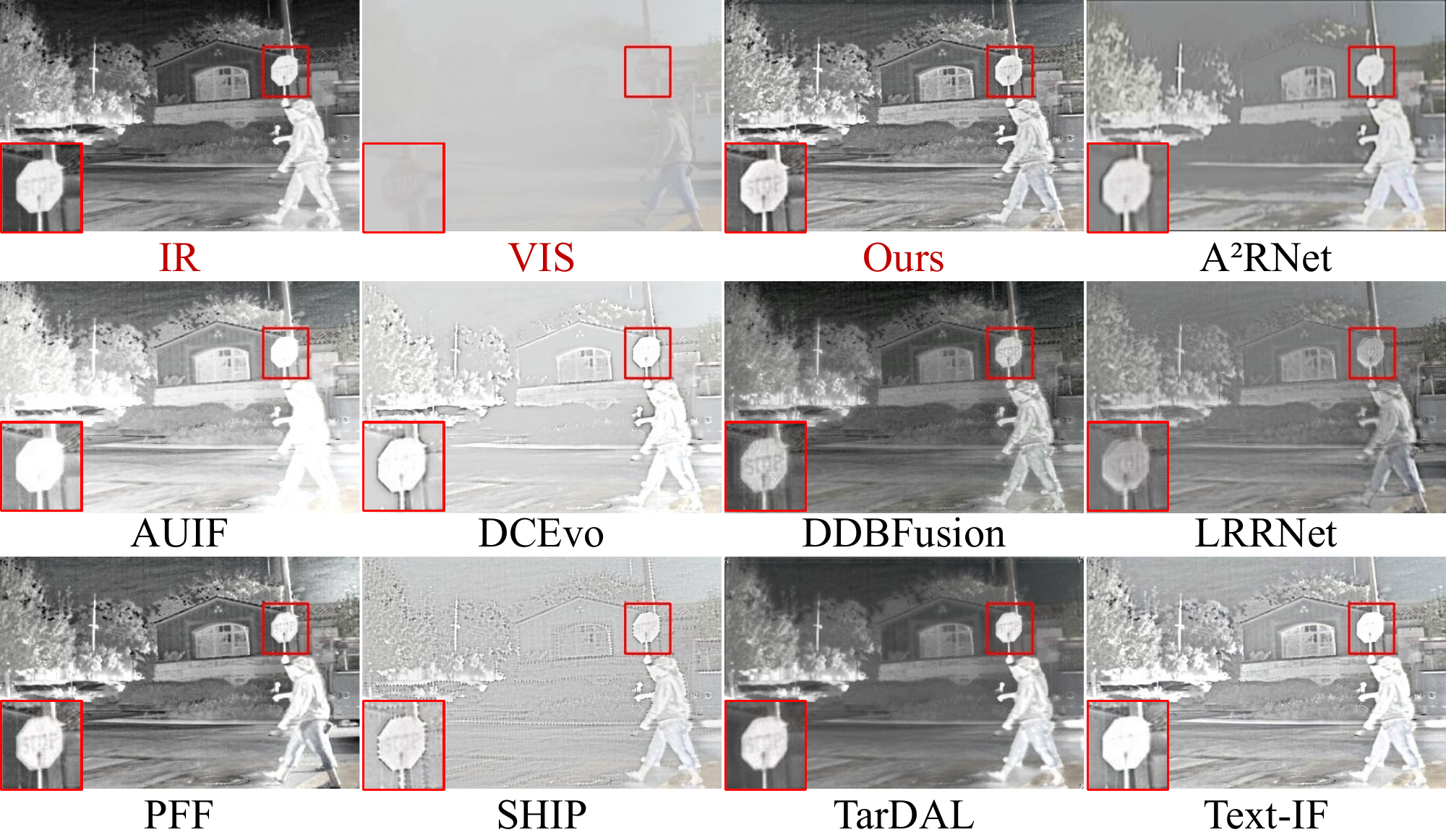}
\captionof{figure}{Qualitative comparison under haze degradation.}
\label{fig:haze_main}
\end{minipage}
\end{figure}

\subsection{Ablation Study}
To validate the effectiveness of each module design, we conduct eight ablation experiments encompassing framework ablations and loss function ablations: Case 1 (ADMM), directly employing traditional ADMM to solve model (\ref{eq:base}), validating the effectiveness of our network architecture design;
Case 2 (DP $w/\mathcal{FP}$), removing learnable parameters from the DP and adopting fixed parameters to guide sparse component learning, validating the effectiveness of learnable DP; Case 3 ($w/o$ $PQ$), directly employing depthwise separable convolution to learn low-rank components, validating the effectiveness of $P$ and $Q$ estimates in Eq. (\ref{eq:admm_updates}) in estimating the nuclear norm; Case 4 ($w/o$ $\mathcal{M}$), removing residual feature $\mathcal{M}$, validating its effectiveness in guiding the model to learn salient structures;
Case 5 (Dense Net), using Dense Net as the backbone, validating the rationality of the SCUN network architecture design;
Cases 6, 7, and 8 ($w/o$ $\mathcal{L}_{str}$, $w/o$ $\mathcal{L}_{edge}$, and $w/o$ $\mathcal{L}_{str}\&\mathcal{L}_{edge}$), respectively removing $\mathcal{L}_{str}$, $\mathcal{L}_{edge}$, and both simultaneously, validating their roles in salient structure and texture learning. Fig.~\ref{fig:ablation_visual_main} and Table~\ref{tab:ablation} report the qualitative and quantitative results on the 40 RoadScene validation pairs. The performance drops in Cases 1 and 5 corroborate both the optimization formulation and the unfolded architecture. Furthermore, the severe degradation in Cases 4 and 6 confirms the critical role of $\mathcal{M}$ and $\mathcal{L}_{str}$ in preserving salient structures.

\subsection{Parameter Sensitivity}
\textbf{Number of Stages $K$.}
SCUN follows an algorithm-unfolding design in which each stage progressively refines the fused representation. To examine the trade-off between fusion quality and computational cost, we vary $K$ and report EN and VIFF on the validation set under the same training protocol in Fig. \ref{fig:paremeters}. As $K$ increases, performance improves overall despite local fluctuations, and both EN and VIFF reach their maxima at $K=13$. This indicates that thirteen stages provide the most effective balance between the low-rank structural component $B$ and sparse detail component $D$. We set $K=13$ to balance validation performance and efficiency.

\noindent \textbf{Trade-off Parameters $\lambda_1$ and $\lambda_2$.}
As shown in Fig. \ref{fig:paremeters}, both metrics attain their best overall values at $\lambda_1=4$ and $\lambda_2=1.3$. Accordingly, we use $K=13$, $\lambda_1=4$, and $\lambda_2=1.3$ in all subsequent experiments.

\subsection{Robustness and Downstream Detection}

\begin{figure}[!t]
\includegraphics[width=0.48\textwidth]{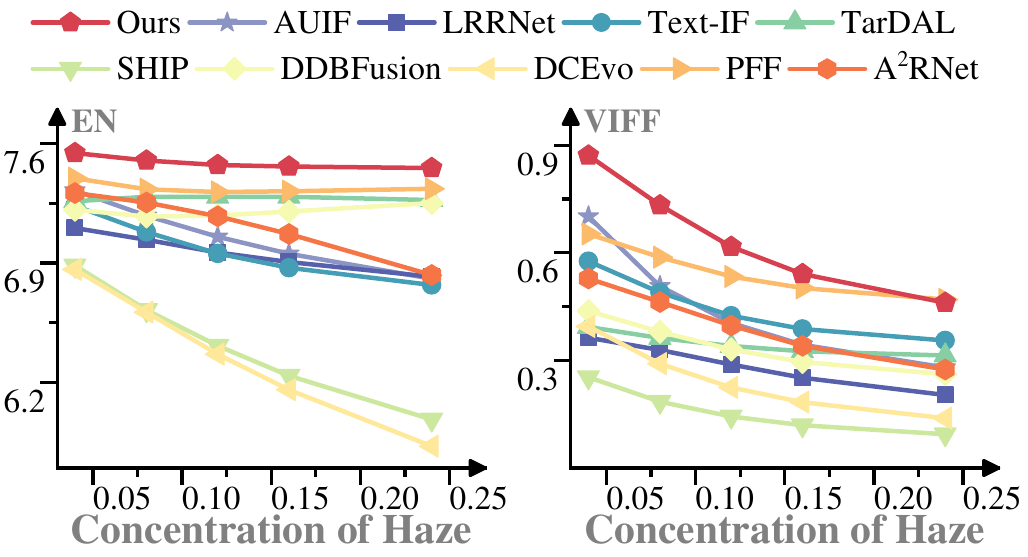}
\captionof{figure}{Quantitative robustness as the haze concentration in the visible input increases.}
\label{fig:haze_curve_main}
\end{figure}

\begin{figure}[!t]
\centering
\includegraphics[width=0.93\linewidth]{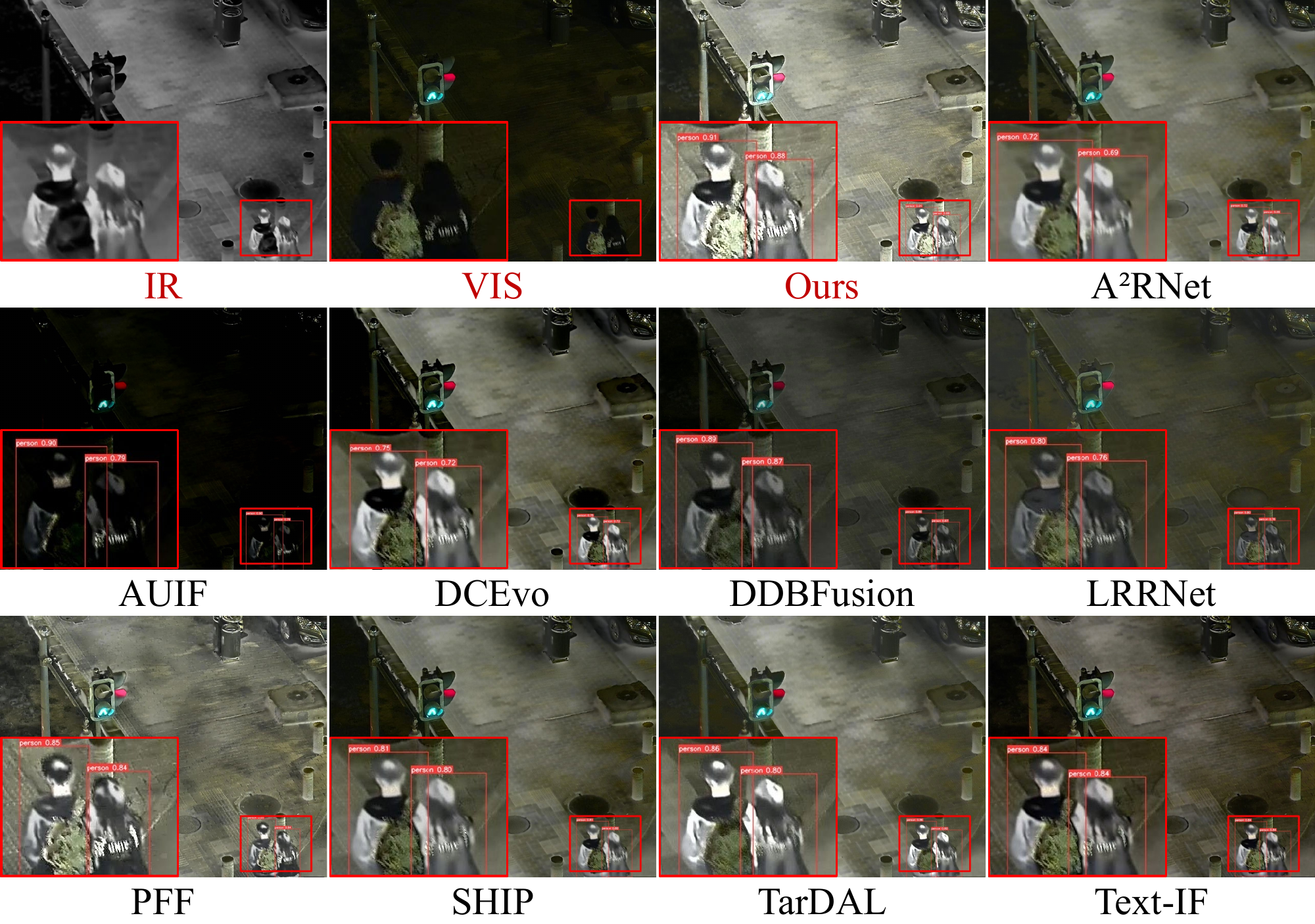}
\caption{Object detection comparison on LLVIP.}
\label{fig:object_detction}
\end{figure}

\begin{table}[!t]
\centering

\small
\renewcommand\arraystretch{1.1} 
\setlength{\tabcolsep}{9pt}
\resizebox{\linewidth}{!}{
\begin{tabular}{lccccccc}
\toprule
Method & $\mathcal{P}$ & $\mathcal{R}$ & @.5 & @.6 & @.7 & @.8 & @.5:.95 \\
\midrule
AUIF & 0.972 & 0.955 & 0.982 & 0.958 & 0.910 & 0.665 & 0.693 \\
A$^2$RNet & 0.963 & 0.918 & 0.985 & 0.967 & 0.838 & 0.459 & 0.613 \\
DCEvo & 0.957 & 0.930 & 0.984 & \textbf{0.984} & 0.843 & 0.316 & 0.583 \\
DDBFusion & \textbf{0.986} & 0.945 & 0.973 & 0.954 & 0.879 & 0.697 & 0.690 \\
LRRNet & 0.967 & 0.950 & 0.973 & 0.948 & 0.870 & 0.572 & 0.640 \\
PFF & 0.970 & 0.945 & 0.976 & 0.949 & 0.848 & 0.491 & 0.621 \\
SHIP & 0.986 & 0.945 & 0.975 & 0.955 & 0.868 & 0.551 & 0.652 \\
TarDAL & 0.972 & 0.939 & 0.982 & 0.935 & 0.843 & 0.647 & 0.670 \\
Text-IF & 0.959 & 0.936 & 0.977 & 0.940 & 0.865 & 0.618 & 0.665 \\
SCUN & 0.980 & \textbf{0.963} & \textbf{0.985} & 0.977 & \textbf{0.914} & \textbf{0.743} & \textbf{0.717} \\
\bottomrule
\end{tabular}}
\caption{Object detection results on LLVIP.}
\label{table:object_detction}
\end{table}

\textbf{Visible-image degradation.} SCUN performs feature-domain low-rank decomposition, where low-rank $B$ captures global structure and suppresses noise while sparse $D$ preserves high-frequency details. LLVIP results demonstrate its low-light robustness. Following \cite{2}, we further evaluate SCUN under varying simulated rain and haze using a unified validation protocol. Fig. \ref{fig:rain_main} shows that complementary infrared cues help SCUN retain rain-obscured structures. Figs. \ref{fig:haze_main} and \ref{fig:haze_curve_main} confirm that SCUN preserves scene details with competitive EN and VIFF scores under heavier haze. Quantitative rain results are in the Appendix.

\begin{figure}[!t]
\centering
\includegraphics[width=0.92\linewidth]{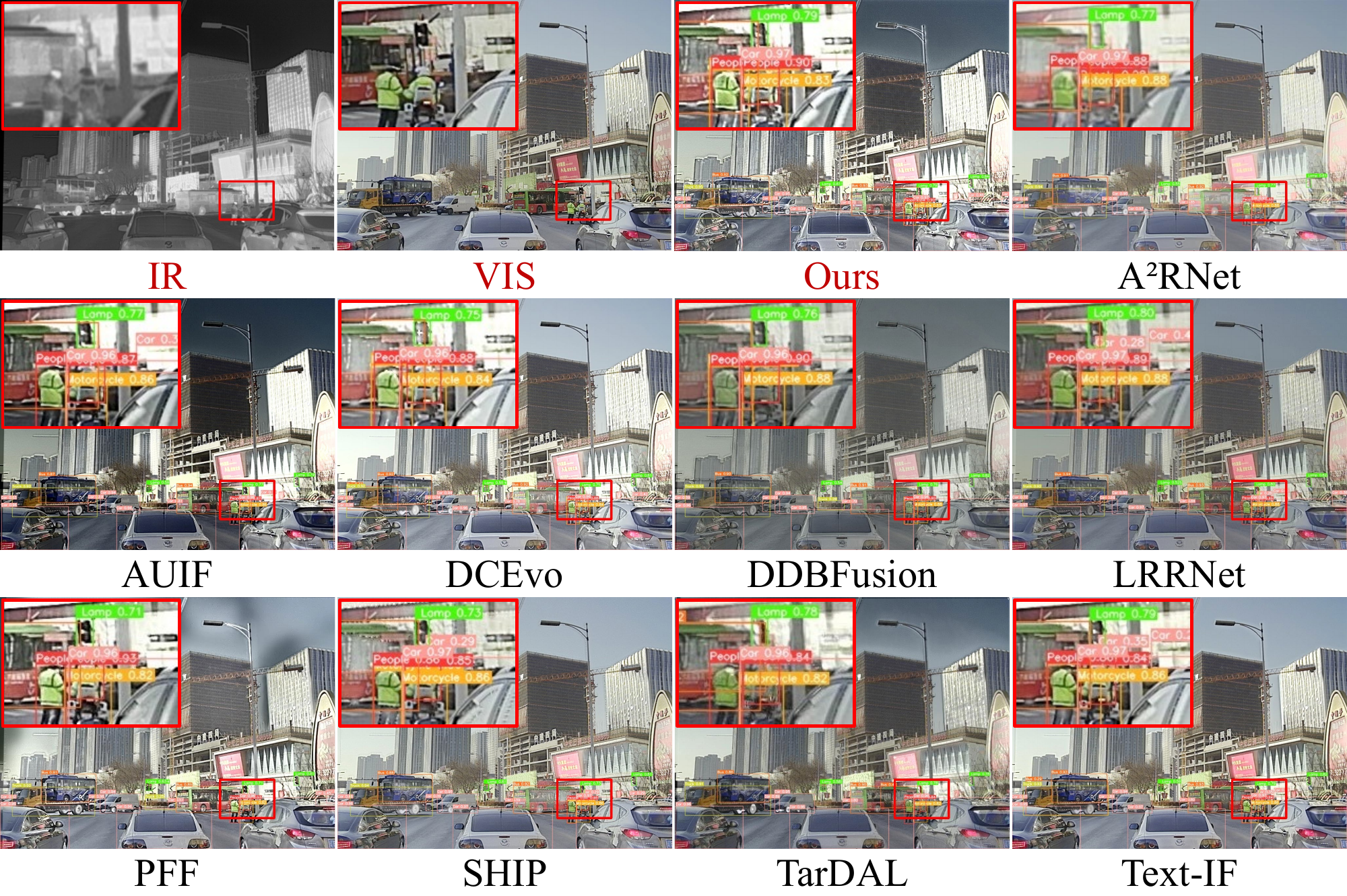}
\caption{Object detection comparison on M$^3$FD.}
\label{fig:m3fd_detection}
\end{figure}

\noindent \textbf{Object detection.} We use the same YOLOv5 configuration for every fusion method on the M$^3$FD detection split and 3,460 LLVIP pairs divided 0.6/0.2/0.2 for training, validation, and testing. Table~\ref{table:object_detction} reports the aggregate scores. As illustrated in the qualitative and quantitative results in Fig. \ref{fig:object_detction} and Table \ref{table:object_detction}, SCUN not only achieves the highest $\mathcal{R}$ but also exhibits excellent mAP across various thresholds, indicating its capability to reliably detect targets in low-light conditions.  It similarly outperforms competing SOTA methods on M$^3$FD, as demonstrated in Fig.~\ref{fig:m3fd_detection} and Table~\ref{tal:m3fd_detection}. This gain stems from our model-guided integration of complementary structural features across source modalities. Conversely, DUN-based methods such as AUIF and LRRNet lack feature-level complementary modeling, weakening scene representation and degradation resistance, whereas data-driven DL methods lack explicit mathematical modeling and struggle in complex scenarios due to their black-box nature.

\begin{table}[!t]
\centering

\small
\renewcommand\arraystretch{1.1} 
\setlength{\tabcolsep}{9pt}
\resizebox{\linewidth}{!}{\begin{tabular}{lccccccc}
\toprule
Method & Per & Car & Bus & Mot & Tru & Lam & mAP \\
\midrule
AUIF & 0.782 & 0.909 & 0.886 & 0.678 & 0.794 & 0.810 & 0.811 \\
A$^2$RNet & \textbf{0.795} & 0.906 & 0.886 & 0.659 & 0.810 & 0.798 & 0.809 \\
DCEvo & 0.780 & 0.907 & 0.891 & 0.675 & 0.788 & 0.815 & 0.809 \\
DDBFusion & 0.794 & 0.910 & 0.882 & 0.703 & 0.805 & 0.801 & 0.816 \\
LRRNet & 0.780 & 0.911 & 0.878 & 0.694 & 0.804 & 0.798 & 0.811 \\
PFF & 0.786 & 0.908 & 0.897 & 0.710 & 0.786 & 0.793 & 0.813 \\
SHIP & 0.790 & 0.909 & 0.877 & 0.673 & 0.812 & 0.810 & 0.812 \\
TarDAL & \textbf{0.795} & 0.904 & 0.873 & 0.644 & 0.806 & 0.775 & 0.800 \\
Text-IF & 0.787 & 0.908 & 0.867 & \textbf{0.716} & 0.811 & \textbf{0.833} & 0.820 \\
SCUN & 0.791 & \textbf{0.912} & \textbf{0.900} & 0.696 & \textbf{0.817} & 0.822 & \textbf{0.823} \\
\bottomrule
\end{tabular}}
\caption{Object detection results on M$^3$FD.}
\label{tal:m3fd_detection}
\end{table}

\section{Conclusion}
We presented SCUN, a saliency-constrained feature-domain unfolding network for IVIF. Its low-rank, sparse, and residual-guided variables make global structure, local detail, and cross-modal discrepancy explicit within one optimization model, while LRD, DP, and SCS translate these roles into learnable updates. Across four datasets, SCUN improves fusion quality, remains effective as visible-image haze increases, and benefits downstream detection. These results support feature-domain unfolding as an interpretable way to balance visible texture and infrared targets.

\section*{Acknowledgments}
This work was supported by the National Natural Science Foundation of China under Grant No. 62162065; the Yunnan Province Visual and Cultural Innovation Team under Grant No. 202505AS350009; the Yunnan Fundamental Research Key Projects Grant No. 202601AS070109; the Joint Special Project Research Foundation of Yunnan Province under Grant No. 202401BF070001023; the Youth Project of the Key Scientific Research Program of Higher Education Institutions in Henan Province under Grant No. 27AQ520015; and the Nanyang Normal University Doctoral Special Project under Grant No. 261103.

\bibliography{Cite}
\end{document}